\documentclass[10pt,twocolumn,letterpaper]{article}
\usepackage[pagenumbers]{cvpr}
\usepackage{amsmath,amssymb,booktabs,graphicx,tabularx}
\usepackage{colortbl}
\usepackage{microtype}
\usepackage{placeins}

\newcolumntype{Y}{>{\raggedright\arraybackslash}X}

\definecolor{cvprblue}{rgb}{0.21,0.49,0.74}
\usepackage[pagebackref,breaklinks,colorlinks,allcolors=cvprblue]{hyperref}
\usepackage{multirow}
\definecolor{gaincolor}{RGB}{0, 135, 68}
\definecolor{oursbg}{RGB}{240, 246, 252}
\definecolor{darkgreen}{RGB}{0,128,0}

\hypersetup{pdftitle={MOCNav: Direction-Aware Evidence Competition over Multi-view Object-Centric Memory for Object-Goal Navigation},pdfauthor={Jianfei Yang, Ke Li, Di Wang, Guo Yu, Nan Luo, Kaibing Zhang, Quan Wang},pdfsubject={arXiv preprint}}
\def\confName{CVPR}
\def\confYear{2027}
\title{MOCNav: Direction-Aware Evidence Competition over Multi-view Object-Centric Memory for Object-Goal Navigation}
\author{%
Jianfei Yang\textsuperscript{1*},\quad
Ke Li\textsuperscript{1*},\quad
Di Wang\textsuperscript{1\textdagger},\quad
Guo Yu\textsuperscript{1},\quad
Nan Luo\textsuperscript{1},\quad
Kaibing Zhang\textsuperscript{2},\quad
Quan Wang\textsuperscript{1}\\[4pt]
{\normalsize
\textsuperscript{1}Xidian University\quad
\textsuperscript{2}Xi'an Polytechnic University}\\[-2pt]
}

\makeatletter
\patchcmd{\@maketitle}{\vspace*{12pt}}{\vspace*{0pt}}{}{\PackageError{MOCNav}{Title spacing patch failed}{}}
\patchcmd{\@maketitle}{\vspace*{24pt}}{\vspace*{12pt}}{}{\PackageError{MOCNav}{Author spacing patch failed}{}}
\makeatother

\begin{document}
\twocolumn[{
\renewcommand\twocolumn[1][]{#1}%
\maketitle
\vspace{-6mm}
\begin{center}
    \centering
    \includegraphics[width=\textwidth]{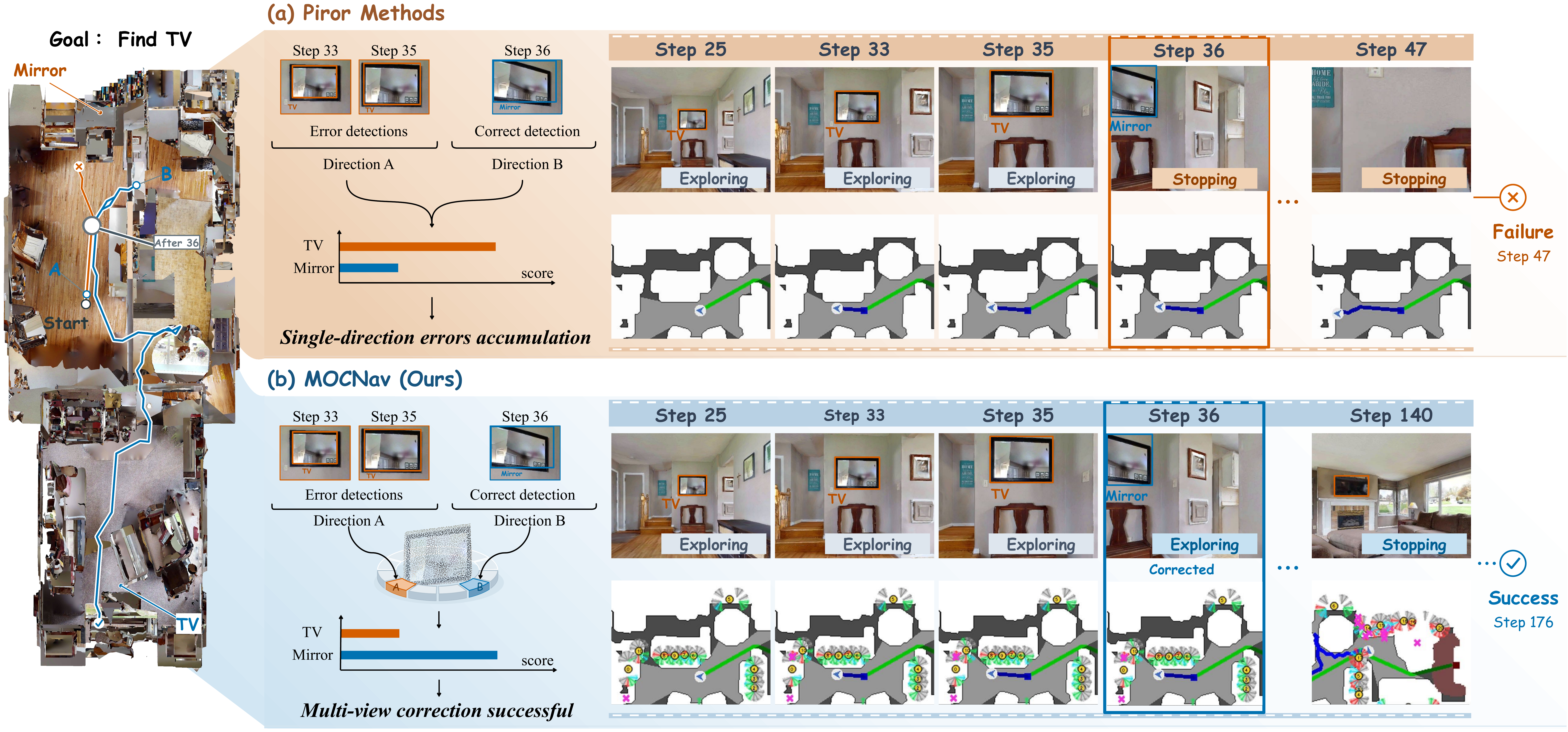}
    \captionsetup{hypcap=false}
    \captionof{figure}{Given the same correct observation,
    \textbf{(a) ApexNav} fails to correct the mistaken target belief reinforced by repeated false positives;
    \textbf{(b) MOCNav(Ours)} preserves corrective evidence in directional memory and uses MCV to correct the error and continue exploring.}
    \label{fig:teaser}
\end{center}
}]

\newcommand\blfootnote[1]{\begingroup\renewcommand\thefootnote{}\NoHyper\footnote{#1}\endNoHyper\addtocounter{footnote}{-1}\endgroup}
\blfootnote{\textsuperscript{*}Equal contribution.}
\blfootnote{\textsuperscript{\textdagger}Corresponding author.}

\begin{abstract}
% Object-goal navigation requires an agent to find a target object in an unfamiliar environment and stop nearby. Existing methods associate successive observations in 3D object memory and fuse category evidence for target confirmation. However, fusion that ignores viewing direction can allow repeated misidentifications from similar viewpoints to dominate object scores, overwhelming sparse counter-evidence from other directions and causing premature stops at visually similar distractors. We propose \textbf{MOCNav}, which builds a 3D memory centered on each observed object and retains category evidence separately by viewing direction. On this memory, we develop \textbf{Direction-aware Competitive Fusion (DCF)} to bound each direction's cumulative support and fuse competing evidence for target and confusable categories across directions. This allows counter-evidence from less frequently observed directions to help correct persistent misidentifications, enabling the agent to abandon incorrect candidates and continue exploring. Experiments on HM3Dv1, HM3Dv2, and MP3D validate the design. On HM3Dv2, MOCNav achieves \textbf{83.5\% SR and 42.2\% SPL}.
Object-goal navigation (ObjectNav) requires an agent to locate a target object in an unknown environment and stop nearby. Existing methods often accumulate detection evidence for a candidate object across multiple frames to obtain an object-level confidence score. However, when the same distractor is repeatedly misclassified as the target from similar viewpoints, this accumulation reinforces the error, assigning high confidence to an incorrect candidate in the agent's memory and causing premature stopping. In this paper, we find that such misclassifications can often be corrected simply by changing the viewpoint. Motivated by this observation, we propose \textbf{MOCNav}, a zero-shot ObjectNav framework with a multi-view object-centric memory mechanism that partitions observations by viewing direction to preserve view-specific evidence for distinguishing targets from distractors. Building on this memory, we introduce Multi-view Consensus Verification (MCV), which aggregates target and non-target evidence across viewing directions to determine whether to stop or continue exploring. Extensive experiments on three benchmarks, i.e., HM3D v1, HM3D v2, and MP3D, demonstrate the effectiveness of our approach. In particular, MOCNav sets a new state of the art for zero-shot ObjectNav on HM3D v2, achieving 83.5\% SR and 42.2\% SPL.
\end{abstract}
\begin{figure*}[t]
    \centering
    \includegraphics[width=\textwidth]{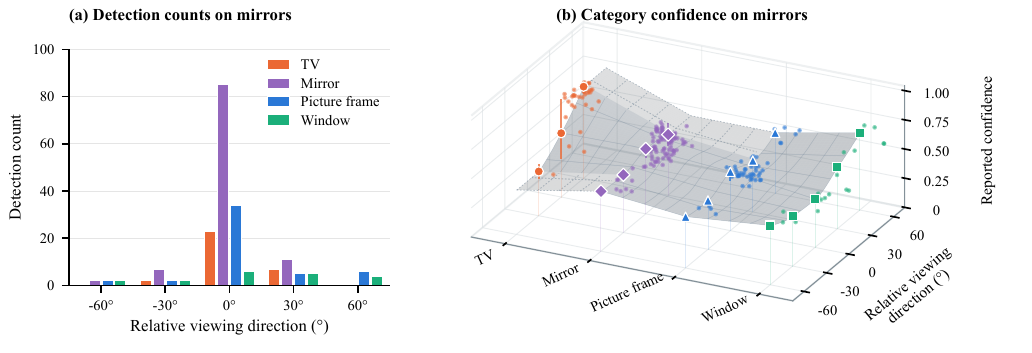}
    \caption{\textbf{Detection counts and confidence across viewing directions.}
Both panels use the same $205$ retained detections from four real mirrors.
\textbf{(a)} Category-wise detection counts in $30^\circ$ bins.
\textbf{(b)} Individual detection scores (small dots) and group means with mirrors weighted equally (large solid markers).
Each mirror uses its most observed sector as a fixed $0^\circ$ reference across episodes.
The surface connects group means; dashed regions show extrapolation.}
    \label{fig:intro_observation}
\end{figure*}

\section{Introduction}
\label{sec:intro}

Object-goal navigation (ObjectNav) requires an agent to explore an unfamiliar environment, identify an instance of a specified target category, and stop within its vicinity~\cite{chaplot2020object,wijmans2020ddppo}. Throughout the navigation process, the agent must evaluate candidate objects to decide whether to continue exploration or stop. Consequently, reliable target verification is critical for making informed stopping decisions.

To improve the reliability of target confirmation, existing methods re-verify candidates or fuse successive observations to reduce the impact of frame-to-frame detection fluctuations~\cite{zhu2025strive,zhang2025apexnav}. These strategies use subsequent observations to reassess candidates, but additional observations do not necessarily provide new discriminative evidence. As shown in Fig.~\ref{fig:teaser}(a), an agent searching for a television repeatedly mistakes a wall-mounted mirror for the target while approaching it from similar viewpoints. These observations fail to correct the initial misidentification and instead reinforce support for the incorrect candidate, ultimately causing the agent to stop prematurely.

One potential cause is that these observations originate from similar directions, capturing the same appearance and thus repeatedly yielding identical judgments. To verify this hypothesis, we analyzed the distribution of detection counts across different relative observation directions, as shown in Fig.~\ref{fig:intro_observation}(a). The results indicate that the distribution of detection counts is highly imbalanced across relative directions: the majority of detections are concentrated in a few nearby viewpoints, while detections from other directions are sparse or missing. We term this imbalance in evidence support across viewing directions \textbf{directional evidence imbalance}. This phenomenon motivates us to further investigate: when repeated observations from similar viewpoints fail to correct a misjudgment, can other directions provide complementary discriminative evidence? To examine this, we further analyzed the detection confidence scores for different categories across relative observation directions in Fig.~\ref{fig:intro_observation}(b). The confidence scores vary significantly with respect to the relative observation direction and category: some categories exhibit high confidence only in specific directions, while dropping significantly or vanishing in others. This suggests that high confidence from a single direction is insufficient for reliable target confirmation, whereas low confidence or category competition in other directions can provide counter-evidence or complementary clues. Therefore, reliable target verification requires synthesizing competing evidence across different directions to correct repetitive misidentifications via cross-directional counter-evidence, while avoiding the premature rejection of true targets due to unfavorable observations from a single direction.

However, recording evidence from different viewing directions does not ensure that it meaningfully influences candidate judgments. In object memories such as that of ApexNav~\cite{zhang2025apexnav}, detections are fused based on accumulated observation volume. As a result, repeated responses from the same direction can receive disproportionate weight, leaving sparse counter-evidence from other directions with little influence on object scores. Effective use of cross-direction evidence thus requires retaining direction-specific support in memory while limiting the cumulative influence of repeated observations within each direction.

To this end, we propose \textbf{MOCNav}, which organizes observations of each candidate object by viewing direction in an object memory and updates candidate judgments through \textbf{Multi-view Consensus Verification (MCV) }. Within each direction, we deduplicate surface coverage and apply bounded weights to control repeated support, preventing a view from dominating the decision simply because it is observed more often. Across directions, MCV integrates competing evidence for the target and confusable categories, allowing counter-evidence from other views to help correct errors while reducing the impact of misclassifications in individual views on true-target confirmation.

Our main contributions are as follows:
\begin{itemize}[leftmargin=*, itemsep=0pt, topsep=2pt]
    \item We revisit the target-confirmation paradigm in ObjectNav and identify directional evidence imbalance: repeated observations from similar viewpoints can reinforce the same misidentification, while sparse counter-evidence from other directions is overwhelmed, causing premature stops at visually similar distractors.

    \item We propose \textbf{MOCNav}, a direction-aware object-centric memory framework. It organizes observations of each candidate by viewing direction in an object memory, deduplicates surface coverage and applies bounded weights within each direction, and fuses competing evidence across directions via \textbf{Multi-view Consensus Verification (MCV)} to support error correction and candidate reassessment.

    \item Extensive experiments on HM3Dv1, HM3Dv2, and MP3D validate the effectiveness of \textbf{MOCNav} and its core mechanisms. On HM3Dv2, MOCNav achieves $83.5\%$ SR and $42.2\%$ SPL, outperforming the baseline by $8.7$ and $5.8$ percentage points, respectively.
\end{itemize}

\begin{figure*}[t]
\centering
\includegraphics[width=\textwidth]{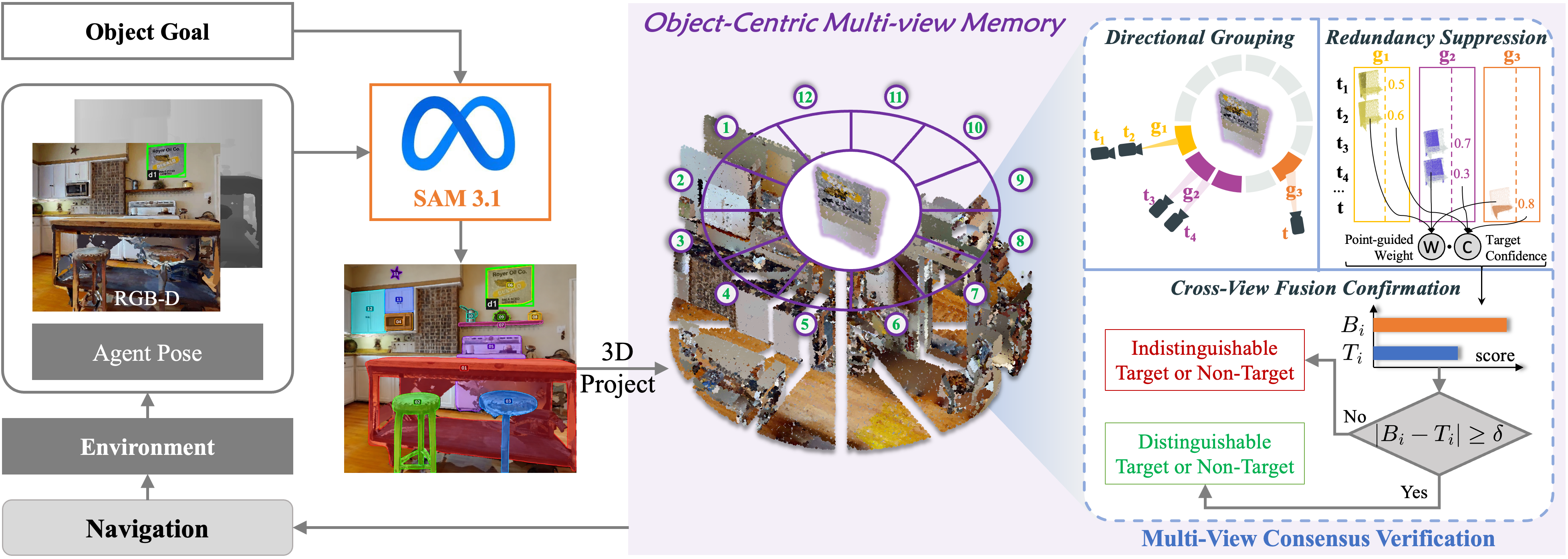}
\caption{\textbf{Overview of MOCNav.}
SAM~3.1 produces category masks and confidence scores, which are back-projected using depth and pose information and associated with persistent 3D objects.
\textbf{Object-Centric Multi-view Memory} preserves evidence for distinguishing targets from visually similar non-target objects.
\textbf{Directional Grouping} organizes observations by object-relative viewing direction, while \textbf{Redundancy Suppression} combines the point-guided weight $W$ with category confidence $C$ to form directional evidence.
\textbf{Cross-View Fusion Confirmation} aggregates this evidence into target support $T_i$ and strongest non-target support $B_i$, whose comparison guides candidate confirmation and navigation.
RGB images and point clouds are from HM3D; displayed confidence values and score bars are schematic.}
\label{fig:method_overview}
\end{figure*}

\section{Related Work}
\label{sec:related}

\subsection{Modular Object-Goal Navigation}
Modular object-goal navigation (ObjectNav) combines pretrained perception, mapping, and planning to search for a specified object category in unseen environments~\cite{ramakrishnan2022poni,ramrakhya2022habitatweb}. Foundation models have advanced this paradigm through open-vocabulary recognition and semantic exploration priors~\cite{majumdar2022zson,nie2025wmnav}. CoW~\cite{gadre2023cows} pairs open-vocabulary localization with frontier-based exploration without task-specific training. L3MVN~\cite{yu2023l3mvn} and ESC~\cite{zhou2023esc} leverage language-model commonsense for frontier selection, while VLFM~\cite{yokoyama2024vlfm} constructs a vision-language value map to guide exploration toward promising regions. These methods mainly address \emph{where to explore}; once a candidate is observed, the agent still needs multi-frame evidence to decide \emph{whether to stop}. MOCNav complements this paradigm by strengthening candidate verification before committing to a stop.

\subsection{Target Verification and View Acquisition}
Recent methods re-evaluate candidates before target confirmation. SG-Nav~\cite{yin2024sgnav} accumulates detection confidence and scene-context credibility, and UniGoal~\cite{yin2025unigoal} integrates scene-graph correction with graph-based goal verification. TriHelper~\cite{zhang2024trihelper} uses a VLM to reject suspected false detections, while CogNav~\cite{cao2025cognav} separates candidate verification from final confirmation via cognitive state transitions. Active verification further acquires informative views: STRIVE~\cite{zhu2025strive} selects clearer views along the approach path for VLM re-verification, MSGNav~\cite{huang2026msgnav} selects final viewpoints using geometric visibility, and CLOSER~\cite{wu2026closer} filters diverse views via appearance-based gating for fine-tuned VLM fusion. These approaches either incur heavy VLM inference overhead or aggregate verification scores without explicitly accounting for directional sampling bias. In contrast, MOCNav achieves lightweight, training-free correction by organizing candidate memory by observation direction and verifying cross-view consensus via MCV.

\subsection{Object Memory and Evidence Aggregation}
Persistent 3D representations associate observations across frames and support semantic retrieval and navigation~\cite{huang2023vlmaps,gu2024conceptgraphs,werby2024hovsg,zhang2026glmap}. ConceptGraphs~\cite{gu2024conceptgraphs} merges associated object point clouds and aggregates semantic features according to observation counts. ApexNav~\cite{zhang2025apexnav} maintains object-level category evidence using point-count-weighted confidence updates and cumulative detection volumes. Although geometric merging consolidates repeated surface measurements, it does not by itself limit their influence on category decisions: repeated detections from similar viewpoints can still reinforce an incorrect candidate. MCV makes this distinction explicit by maintaining voxel-union coverage within directional groups and converting it into bounded support through saturating weights. Cross-direction competitive fusion then allows evidence from other viewpoints to challenge repeated frontal support, without letting observation frequency alone determine the outcome.

\section{Method}

We introduce \textbf{MOCNav}, which builds an \textbf{Object-Centric Multi-view Memory} to retain evidence for distinguishing targets from visually similar non-target objects. Using this memory, \textbf{Multi-View Consensus Verification (MCV)} integrates scores across viewing directions to assess candidates and guide navigation. The design preserves competing observations while limiting the geometric influence of repeatedly observing the same surface.

\subsection{Problem Formulation and Pipeline Overview}
\label{sec:method_overview}
In ObjectNav, an agent seeks an instance of a target category $c^\star$ in an unexplored environment. At timestep $t$, it receives an egocentric RGB-D observation and pose $o_t=(I_t,Z_t,R_t,\mathbf{p}_t)$, where $I_t$ is the RGB image, $Z_t$ is the depth map, and $(R_t,\mathbf{p}_t)\in SE(3)$ maps camera coordinates to world coordinates. The agent uses its observation and spatial memory to select an action from $\{\texttt{move\_forward},\texttt{turn\_left},\texttt{turn\_right},\texttt{stop}\}$.

To inform these actions with an evolving assessment of candidate identity, MOCNav associates successive observations with persistent objects and retains category evidence by viewing direction (Fig.~\ref{fig:method_overview}). SAM~3.1 produces category masks and scores, which \emph{3D Project} back-projects and associates with object instances. Within \emph{Object-Centric Multi-view Memory}, \emph{Directional Grouping} organizes nearby viewing directions, and \emph{Redundancy Suppression} combines deduplicated coverage with category confidence. \emph{Cross-View Fusion Confirmation} then compares target and non-target support to retain, reject, or further reassess navigation candidates.

\subsection{Perception and 3D Back-projection}
\label{sec:method_calibration}

Discriminative evidence depends on the perception front-end. The underlying navigation pipeline~\cite{zhang2025apexnav} uses YOLOv7~\cite{wang2023yolov7} for COCO categories and Grounding DINO~\cite{liu2024groundingdino} for non-COCO categories, followed by MobileSAM~\cite{zhang2023mobilesam} segmentation. We compare alternative front-ends with MCV disabled and other navigation settings fixed. SAM~3.1~\cite{meta2026sam31} achieves the highest HM3Dv2 SR and SPL (Table~\ref{tab:perception-frontends}); we therefore adopt it in place of this detection--segmentation combination.

We inherit the existing LLM-based category-generation procedure~\cite{zhang2025apexnav}, retaining up to four visually confusable non-target categories as $\mathcal{K}^{-}$. Together with the target, these form $\mathcal{K}=\{c^\star\}\cup\mathcal{K}^{-}$, whose category evidence is maintained for each object. For example, \emph{picture frame}, \emph{window}, and \emph{laptop} may accompany \emph{TV}. Each frame, all prompts in $\mathcal{K}$ are submitted to SAM~3.1 in one batched request. The shared backbone and scoring head produce masks and scores $s_k$. We discard detections with $s_k<0.4$ and apply class-agnostic mask NMS with an IoU threshold of $0.6$.

To associate category evidence with objects, each retained mask $M_k$ is back-projected using depth and pose:
\begin{equation}
    \mathbf{x}_{t,u}=R_t\!\left(Z_t(u)K^{-1}\tilde{\mathbf{u}}\right)+\mathbf{p}_t,
    \label{eq:backproj}
\end{equation}
where $K$ is the camera intrinsic matrix and $\tilde{\mathbf{u}}=(u,v,1)^\top$ is a homogeneous pixel coordinate. Existing clustering and association rules~\cite{zhang2025apexnav} merge these points into persistent 3D instances, linking observations and category scores across timesteps.

\subsection{Object-Centric Multi-view Memory}
\label{sec:method_memory}

Associating observations with an object does not distinguish densely sampled approach views from observations acquired elsewhere. The memory in Fig.~\ref{fig:method_overview} retains viewing direction, coverage, and category scores to let different sides of an object contribute separately.

\noindent\textbf{Directional Grouping.}
An approach often yields many observations from nearby positions but few from other directions. To organize evidence by its viewing origin, we group observations by their bearing relative to the object. For instance $i$, fix its initial horizontal center as an anchor $\mathbf{a}_i$. Let $(d_x,d_y)$ denote the horizontal displacement from $\mathbf{a}_i$ to the camera at $t_k$. The bearing is $\theta_{i,k}=\operatorname{wrap}_{[0,2\pi)}[\operatorname{atan2}(d_y,d_x)]$, independent of camera rotation at a fixed position. We initialize $12$ sectors of $30^\circ$, indexed as in the figure:
\begin{equation}
    b_{i,k}=1+\left(\left\lfloor\frac{\theta_{i,k}}{\pi/6}+\frac{1}{2}\right\rfloor\bmod 12\right).
    \label{eq:sector}
\end{equation}
These sectors provide a default angular resolution, not a fixed number of final groups. The observed bearings determine which neighboring sectors should share support, so the memory can consolidate nearby views without treating every occupied sector as a distinct contribution.

Near a sector boundary, small position changes can split nearly identical views across neighboring sectors. After each update, we compute the circular mean bearing of historical observations within each non-empty sector. Adjacent non-empty sectors, including sectors $12$ and $1$, are eligible for merging when their means differ by less than $30^\circ$ in circular distance. We merge pairs in ascending order of angular difference, with each sector participating at most once per update. Each merged pair and each remaining non-empty sector defines one group in $\mathcal{G}_i$.

\noindent\textbf{Redundancy Suppression.}
Within a group, repeatedly observing the same surface should not earn additional geometric weight merely through more frames. We therefore separate accumulated surface coverage from the category assessment updated by subsequent observations. For instance $i$, group $g$, and category $c$, let $\mathcal{O}^{+}_{igc}$ contain filtered detections associated with $i$, with at most one update per instance--category pair per frame. Quantizing their 3D points into a $0.1\,\mathrm{m}$ grid yields surface voxel sets $V_k$ and single-frame weights $w_k=|V_k|$.

Category scores may change across observations; weighting scores $s_k$ by $w_k$ links their influence to the surface observed in each frame. Detection-only updates, however, omit observations where the object is visible but undetected. A visibility miss is recorded only when $i$ is within an unoccluded $5\,\mathrm{m}$ range, agrees with the current depth map~\cite{zhang2025apexnav}, and receives no retained, associated detection of \emph{any} category in $\mathcal{K}$. For categories previously associated with $i$, this adds a zero-score observation to $\mathcal{O}^{-}_{igc}$ with visible-voxel weight $\mu_k\geq0$. Coverage and confidence are
\begin{equation}
\begin{aligned}
    P_{igc}&=\left|\cup_{k\in\mathcal{O}^{+}_{igc}}V_k\right|,\\
    C_{igc}&=\frac{\sum_{k\in\mathcal{O}^{+}_{igc}}w_k s_k}
    {\sum_{k\in\mathcal{O}^{+}_{igc}}w_k+\sum_{k\in\mathcal{O}^{-}_{igc}}\mu_k},
\end{aligned}
    \label{eq:coverage_conf}
\end{equation}
with $C_{igc}=0$ for a zero denominator. The union makes observed surface extent, rather than repeated measurements, the geometric basis of support. Longer observation of an already covered surface does not by itself earn more geometric support, whereas newly revealed surface can still increase coverage during the same approach. Meanwhile, new detections and visibility misses can revise category confidence without erasing previous coverage.

To limit the influence of extensively observed directions, we saturate coverage into the figure's \emph{Point-guided Weight} $W$ and combine it with confidence:
\begin{equation}
    W_{igc}=\frac{P_{igc}}{P_{igc}+\kappa},
    \qquad E_{igc}=W_{igc}C_{igc},
    \label{eq:saturating}
\end{equation}
where $\kappa=128$ gives $W_{igc}=0.5$ at $P_{igc}=128$. Coverage determines how much geometric support a direction can contribute, while confidence summarizes which category its observations favor. Their product allows either factor to limit the resulting evidence. For $c=c^\star$, this is the figure's $W\cdot C$; competing categories use the same computation. Thus, $0\leq E_{igc}\leq W_{igc}<1$: repeated coverage cannot increase geometric weight, but later observations can still revise confidence and directional evidence.

\subsection{Cross-View Fusion Confirmation}
\label{sec:method_consensus}

A high target score from one direction may reflect misleading local appearance, while other directions support a non-target interpretation. We integrate these competing explanations into object-level support.

\noindent\textbf{Reachability-Aware Aggregation.}
Walls and corners can prevent observations from some sides of an object. To account for this, we sample camera positions in each original sector $b\in\{1,\ldots,12\}$ and assess occupancy and height-aware line of sight (LOS). Actual observations take priority: their sectors are \emph{observed}. Otherwise, a sector is \emph{predicted-reachable} if at least one safe camera position has clear LOS. This identifies a potential observation position, not a verified navigation path.

A sector is \emph{confirmed-unreachable} if (i) safe positions exist but all sampled LOS are blocked and none remain unknown, or (ii) no safe positions exist and at least $80\%$ of sampled positions have known occupancy states. Others remain \emph{unknown}. Let $\mathcal{U}_i$ collect confirmed-unreachable sectors. To also suppress low-ranked category responses, $\mathcal{T}_{ig}$ retains at most the top two categories with strictly positive evidence in group $g$. We aggregate
\begin{equation}
\begin{aligned}
    D_i&=\sum_{b=1}^{12}\mathbb{I}[b\notin\mathcal{U}_i],\\
    L_{ic}&=\frac{1}{D_i}\sum_{g\in\mathcal{G}_i}E_{igc}\,
    \mathbb{I}[c\in\mathcal{T}_{ig}],
\end{aligned}
    \label{eq:object_score}
\end{equation}
where $\mathbb{I}[\cdot]$ is the indicator and $L_{ic}=0$ if $D_i=0$. Retaining unknown sectors avoids inflating support merely because exploration is incomplete. A sector that has not yet been visited may still offer a useful view, so missing observations alone cannot justify removing it from the normalization count. The numerator uses merged groups to reduce redundant contributions; the denominator counts original sectors because merging does not reduce potential viewing range. A shared $D_i$ preserves category ranking but affects the magnitudes used by fixed thresholds.

\begin{table*}[t]
\centering
\caption{Comparison with state-of-the-art methods on MP3D, HM3Dv1 and HM3Dv2. SR and SPL denote Success Rate and Success weighted by Path Length, respectively. \textbf{Bold} and \underline{underlined} values indicate the best and second-best performances per metric.}
\label{tab:main-results}
\begin{tabularx}{\textwidth}{lcl*{6}{>{\centering\arraybackslash}X}}
\toprule
\multirow{2}{*}{Method} & \multirow{2}{*}{Training-Free} & \multirow{2}{*}{Venue} & \multicolumn{2}{c}{MP3D} & \multicolumn{2}{c}{HM3Dv1} & \multicolumn{2}{c}{HM3Dv2}\\
\cmidrule(lr){4-5}\cmidrule(lr){6-7}\cmidrule(lr){8-9}
 & & & SR$\uparrow$ & SPL$\uparrow$ & SR$\uparrow$ & SPL$\uparrow$ & SR$\uparrow$ & SPL$\uparrow$\\
\midrule
g3D-LF~\cite{wang2025g3dlf} & $\times$ & CVPR 2025 & 39.0 & \underline{18.8} & 55.6 & 31.8 & -- & -- \\
TrajRAG~\cite{wang2026trajrag} & $\times$ & CVPR 2026 & \underline{42.6} & 18.0 & \underline{62.5} & \underline{33.9} & \underline{78.1} & \underline{40.2} \\
CompassNav~\cite{li2026compassnav} & $\times$ & ICLR 2026 & 42.0 & 17.5 & -- & -- & -- & -- \\
VLFM~\cite{yokoyama2024vlfm} & $\times$ & ICRA 2024 & 36.4 & 17.5 & 52.5 & 30.4 & 63.6 & 32.5 \\
\midrule
L3MVN~\cite{yu2023l3mvn} & $\checkmark$ & IROS 2023 & 34.9 & 14.5 & 50.4 & 23.1 & 36.3 & 15.7 \\
InstructNav~\cite{long2024instructnav} & $\checkmark$ & CoRL 2024 & -- & -- & -- & -- & 58.0 & 20.9 \\
%VLFM$^{*}$~\cite{yokoyama2024vlfm} & $\checkmark$ & ICRA 2024 & 32.5 & 15.9 & 50.9 & 23.6 & 56.9 & 27.5 \\
SG-Nav~\cite{yin2024sgnav} & $\checkmark$ & NeurIPS 2024 & 40.2 & 16.0 & 54.0 & 24.9 & 49.6 & 25.5 \\
BeliefMapNav~\cite{zhou2025beliefmapnav} & $\checkmark$ & NeurIPS 2025 & 37.3 & 17.6 & 61.4 & 30.6 & -- & -- \\
UniGoal~\cite{yin2025unigoal} & $\checkmark$ & CVPR 2025 & 41.0 & 16.4 & 54.5 & 25.1 & -- & -- \\
GLMap~\cite{zhang2026glmap} & $\checkmark$ & CVPR 2026 & 42.5 & 18.3 & \textbf{62.7} & 33.7 & -- & -- \\
MSGNav~\cite{huang2026msgnav} & $\checkmark$ & CVPR 2026 & -- & -- & -- & -- & 74.1 & 33.4 \\
ApexNav~\cite{zhang2025apexnav} & $\checkmark$ & RA-L 2025 & 39.0 & 17.3 & 58.8 & 32.8 & 74.8 & 36.4 \\
\midrule
\rowcolor{oursbg}
\textbf{MOCNav (Ours)} & $\checkmark$ & -- &
\textbf{42.9} &
\textbf{19.7} &
61.6 &
\textbf{35.4} &
\textbf{83.5} &
\textbf{42.2}\\
\bottomrule
\end{tabularx}
\end{table*}

\noindent\textbf{Candidate Confirmation and Switching.}
Define target support $T_i=L_{ic^\star}$ and strongest non-target support $B_i=\max_{c\in\mathcal{K}^{-}}L_{ic}$, with $B_i=0$ when $\mathcal{K}^{-}$ is empty. The figure's absolute margin $|T_i-B_i|$ measures separation, while the sign of $T_i-B_i$ identifies the more strongly supported interpretation. When $T_i-B_i\geq\delta$, evidence supports the target hypothesis and the candidate remains eligible for selection. The agent continues its approach if this candidate is already the current goal. A non-target interpretation triggers a veto only when one non-target category strictly outranks every other category and
\begin{equation}
    B_i\geq\tau,\qquad B_i-T_i\geq\delta,
    \label{eq:veto}
\end{equation}
where $\tau=\delta=0.02$. Insufficient margins or ties leave candidates unresolved and eligible for subsequent reassessment. Further observations acquired during navigation can then strengthen either interpretation without forcing an early categorical decision.

Further observations can change this judgment. Let $\mathcal{R}_t$ contain vetoed candidates at time $t$; each navigation branch retains $\hat{\mathcal{C}}_{r,t}=\mathcal{C}_{r,t}\setminus\mathcal{R}_t$. If the current goal is vetoed, the agent switches to the highest-priority remaining candidate or resumes frontier exploration if none remain. Evidence and reachability are reevaluated each timestep, restoring eligibility when veto conditions cease to hold. Neither target support nor restored eligibility directly triggers \texttt{stop}, which remains governed by the navigation policy's stopping conditions.

\section{Experiments}
\label{sec:experiments}
\setcounter{dbltopnumber}{2}
\setlength{\textfloatsep}{10pt plus 2pt minus 2pt}
\setlength{\floatsep}{8pt plus 2pt minus 2pt}
\setlength{\dblfloatsep}{8pt plus 2pt minus 2pt}
\captionsetup[figure]{skip=5pt}
\setlength{\dbltextfloatsep}{10pt plus 2pt minus 2pt}

\subsection{Experimental Setup}
\label{sec:exp_setup}

\noindent\textbf{Datasets and metrics.}
We evaluate MOCNav in Habitat~\cite{savva2019habitat} using
$2{,}000$ episodes from HM3Dv1~\cite{ramakrishnan2021hm3d},
$1{,}000$ episodes from HM3Dv2~\cite{yadav2023hm3dsem}, and
$2{,}195$ episodes from MP3D~\cite{chang2017matterport3d}.
We report success rate and success weighted by path length,
denoted by SR and SPL, respectively~\cite{anderson2018evaluation,batra2020objectnav}.
An episode is successful if the agent stops within
$0.2\,\mathrm{m}$ of a visible instance of the target category.

\noindent\textbf{Implementation details.}
Our MOCNav builds on ApexNav~\cite{zhang2025apexnav}, retaining its
occupancy mapping, frontier scoring, planner, and locomotion
controller.
We use SAM~3.1~\cite{meta2026sam31}
as the perception front-end.
We retain ApexNav's LLM-generated admission thresholds for
bed, chair, couch, plant, toilet, and TV, set to
$0.65$, $0.50$, $0.60$, $0.40$, $0.45$, and $0.45$, respectively.
Before the first target observation, we retire at most one
frontier per episode if its distance fails to decrease over
$14$ planning samples.
For sector visibility estimation, samples are restricted to
within $\pm10^\circ$ of sector centers and
$0.6$--$4.2\,\mathrm{m}$ from instance contours.

\begin{figure}[!t]
\centering
\includegraphics[width=\linewidth]{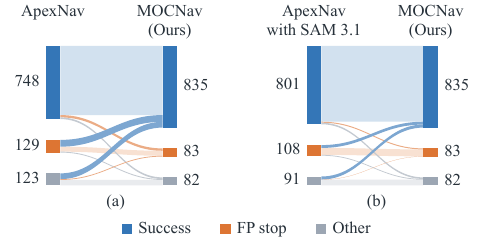}
\caption{\textbf{Paired navigation outcomes on HM3Dv2.}
Panels~a and~b compare MOCNav with ApexNav and ApexNav
equipped with SAM~3.1, respectively.
Ribbons connect outcomes for the same episodes, with widths
proportional to episode counts.
Numbers indicate category totals.
Other denotes all failures excluding false-positive stops.}
\label{fig:paired-outcomes}
\end{figure}

\begin{figure*}[!t]
\centering
\includegraphics[width=\textwidth]{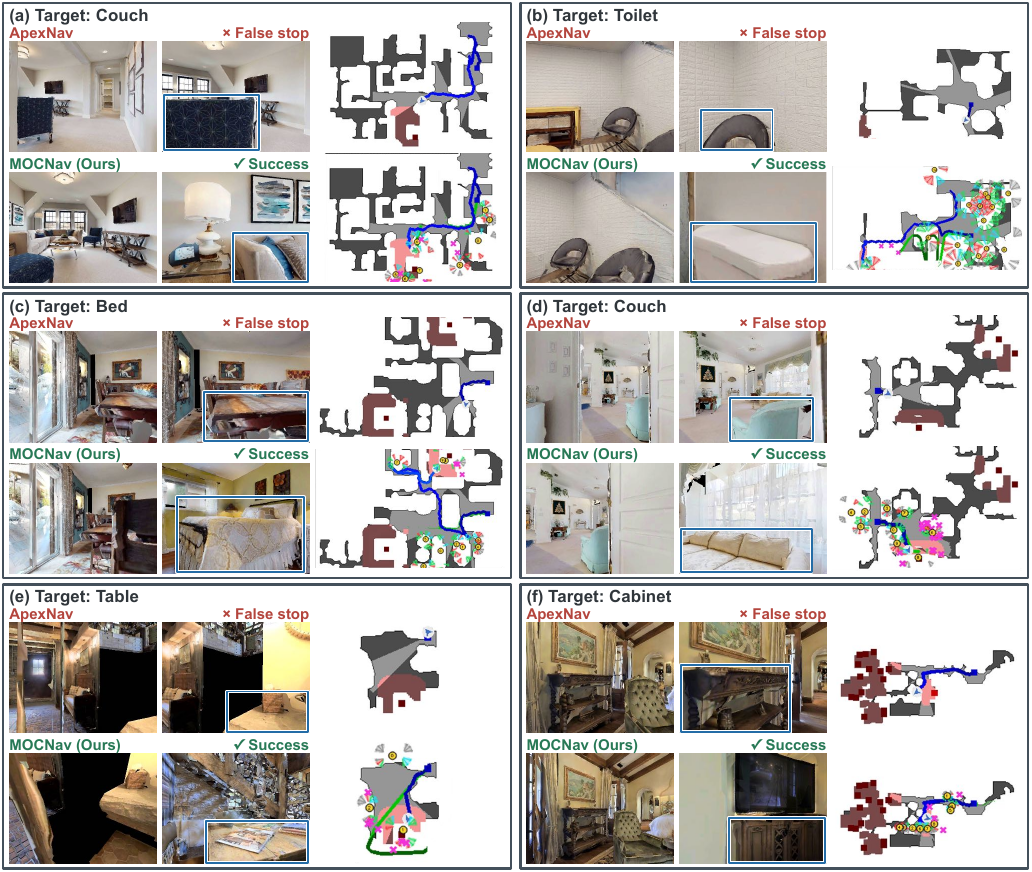}
\caption{\textbf{Paired navigation observations and trajectories.}
Each case compares ApexNav above MOCNav under the same
scene, target category, and starting pose.
Each method row shows an intermediate observation,
the actual stopping view, and a top-down navigation map
from left to right.
Insets highlight the objects at the stopping locations.}
\label{fig:qualitative-gallery}
\end{figure*}

\subsection{Quantitative Results}
\label{sec:exp_main}
Table~\ref{tab:main-results} compares MOCNav with existing
methods on MP3D, HM3Dv1, and HM3Dv2.

\noindent\textbf{Results on MP3D.}
MOCNav achieves $42.9\%$ SR and $19.7\%$ SPL, ranking first
in both metrics among the compared methods.
The SR results are closely matched, with TrajRAG and GLMap
reaching $42.6\%$ and $42.5\%$, respectively.
MOCNav's advantage is more evident in SPL, where it exceeds
the strongest prior result of $18.8\%$ reported by g3D-LF.
Compared with ApexNav, which achieves $39.0\%$ SR and
$17.3\%$ SPL, MOCNav improves both metrics.
It therefore remains competitive in successful goal reaching
while achieving the strongest success-weighted path performance.

\noindent\textbf{Results on HM3Dv1.}
MOCNav achieves $61.6\%$ SR and $35.4\%$ SPL.
Its SR remains below GLMap at $62.7\%$ and TrajRAG at
$62.5\%$, while its SPL exceeds both methods, which achieve
$33.7\%$ and $33.9\%$, respectively.
This distinction highlights the performance profile of MOCNav
on HM3Dv1: its strongest result lies in SPL, while SR remains
competitive with the leading methods.
Relative to ApexNav, MOCNav improves SR from $58.8\%$
to $61.6\%$ and SPL from $32.8\%$ to $35.4\%$,
showing gains in both metrics over the base system.

\noindent\textbf{Results on HM3Dv2.}
MOCNav achieves $83.5\%$ SR and $42.2\%$ SPL, outperforming
all compared methods in both metrics.
TrajRAG provides the strongest competing results at
$78.1\%$ SR and $40.2\%$ SPL, while ApexNav achieves
$74.8\%$ SR and $36.4\%$ SPL.
In contrast to the closely matched SR results on MP3D and
HM3Dv1, MOCNav establishes a clearer SR lead on HM3Dv2
while also retaining the highest SPL.
These results show its strongest overall advantage among
the three benchmark comparisons.

% Table~\ref{tab:main-results} summarizes navigation results on the three benchmarks. MOCNav improves both SR and SPL on HM3Dv1, HM3Dv2, and MP3D, demonstrating navigation gains across different evaluation environments.

% \noindent\textbf{Results on MP3D.}
% MOCNav achieves $42.9\%$ SR and $19.7\%$ SPL, improving over the baseline by $3.9$ and $2.4$ percentage points. Among $2{,}194$ matched episodes, $214$ baseline failures become successes and $129$ successes become failures, yielding $85$ additional successes (McNemar $p\approx5\times10^{-6}$).

% \noindent\textbf{Results on HM3Dv1.}
% MOCNav increases SR from $58.8\%$ to $61.6\%$ and SPL from $32.8\%$ to $35.4\%$. Across $2{,}000$ matched episodes, it succeeds on $111$ baseline failures and fails on $55$ baseline successes (McNemar $p\approx2\times10^{-5}$). FP stops decrease from $280$ to $237$, a $15.4\%$ relative reduction ($p\approx5\times10^{-4}$).

% \noindent\textbf{Results on HM3Dv2.}
% MOCNav reaches $83.5\%$ SR and $42.2\%$ SPL, compared with $74.8\%$ and $36.4\%$ for ApexNav. The gains of $8.7$ and $5.8$ percentage points are the largest across our three benchmark comparisons.

\begin{table*}[!t]
\centering
\small
\renewcommand{\arraystretch}{1.15}
\caption{\textbf{Ablation of perception front-ends and MCV on HM3Dv2.}
SR and SPL are reported as percentages over $1{,}000$ episodes.
MCV gains denote changes from disabling to enabling MCV,
in percentage points.
Time denotes mean per-step perception latency in milliseconds.}
\label{tab:perception-frontends}
\label{tab:end-to-end-ablation}
\label{tab:perception-latency}
\begin{tabularx}{\textwidth}{cl*{6}{>{\centering\arraybackslash}X}c}
\toprule
 \multirow{2}{*}{Exp.}
 & \multirow{2}{*}{Front-end}
 & \multicolumn{2}{c}{w/o MCV}
 & \multicolumn{2}{c}{w/ MCV}
 & \multicolumn{2}{c}{MCV gain}
 & \multirow{2}{*}{Time$\downarrow$} \\
\cmidrule(lr){3-4}
\cmidrule(lr){5-6}
\cmidrule(lr){7-8}
 &
 & SR$\uparrow$ & SPL$\uparrow$
 & SR$\uparrow$ & SPL$\uparrow$
 & $\Delta$SR & $\Delta$SPL & \\
\midrule
 1
 & YOLOv7 + GDINO + MobileSAM\textsuperscript{*}
 & 74.8 & 36.4 & 76.2 & 36.4 & +1.4 & 0.0 & 132 \\
 2
 & GDINO + MobileSAM
 & 66.1 & 26.5 & 67.5 & 27.3 & +1.4 & +0.8 & 197 \\
 3
 & GDINO + SAM~2.1
 & 67.2 & 26.8 & 68.5 & 27.1 & +1.3 & +0.3 & 234 \\
 4
 & YOLOE
 & 74.5 & 36.5 & 75.5 & 37.5 & +1.0 & +1.0 & 304 \\
 5
 & SAM~3.1
 & \textbf{80.1} & \textbf{40.6}
 & \textbf{83.5} & \textbf{42.2}
 & \textbf{+3.4} & \textbf{+1.6} & 384 \\
\bottomrule
\end{tabularx}
\par\vspace{2pt}
\begin{minipage}{\textwidth}
\footnotesize\raggedright
\textsuperscript{*} Following ApexNav~\cite{zhang2025apexnav},
object detection uses YOLOv7 for categories in the COCO
label set and GDINO for categories outside it.
\end{minipage}
\end{table*}

\begin{table}[!t]
\centering
\caption{\textbf{MCV across navigation frameworks on HM3Dv2.}
Each framework is evaluated with and without MCV.}
\label{tab:cross-framework}
\begin{tabular}{lcc}
\toprule
Method & SR$\uparrow$ & SPL$\uparrow$ \\
\midrule
ApexNav & 74.8 & 36.4 \\
ApexNav + MCV & \textbf{76.2} \textcolor{darkgreen}{$\uparrow$ 1.4} & 36.4 \textcolor{gray}{--} \\
\midrule
MSGNav & 73.5 & 32.8 \\
MSGNav + MCV & \textbf{76.4} \textcolor{darkgreen}{$\uparrow$ 2.9} & \textbf{34.0} \textcolor{darkgreen}{$\uparrow$ 1.2} \\
\bottomrule
\end{tabular}
\end{table}

\noindent\textbf{Paired Outcome Analysis.}
Figure~\ref{fig:paired-outcomes} traces paired episode outcomes
on HM3Dv2.
In panel~a, MOCNav increases successful episodes from $748$
to $835$, while reducing FP stops from $129$ to $83$
and other failures from $123$ to $82$.
The ribbons show that MOCNav recovers episodes from both
baseline failure categories, although some previously
successful episodes also become failures.
Panel~b further compares the methods using the same
SAM~3.1 front-end.
ApexNav achieves $801$ successes, $108$ FP stops, and $91$
other failures, while MOCNav retains more successes and
fewer failures in both categories.
The remaining gap under a shared front-end indicates
additional gains beyond the perception upgrade,
particularly in successful completion and false-positive
stop reduction.

% \noindent\textbf{Results Visualization.}
% Figure~\ref{fig:outcome-sankey} compares outcomes for matched episodes. FP stops denote issuing \texttt{STOP} without satisfying the success criterion; Other groups the remaining failures. In Fig.~\ref{fig:outcome-sankey}(a), MOCNav recovers $128$ failed episodes, while $41$ previously successful episodes become failures, yielding $87$ additional successes. Of the recoveries, $69$ come from FP stops---more than half. These recoveries show that improved target confirmation can help the agent move past incorrect candidates and complete navigation.

% Figure~\ref{fig:outcome-sankey}(b) further examines MCV with the SAM~3.1 front-end held fixed. MCV recovers $60$ failed episodes, including $29$ that previously ended in FP stops, while $26$ previously successful episodes become failures, raising SR from $80.1\%$ to $83.5\%$. Recovering FP-stop episodes without changing the perception model shows that stronger recognition still benefits from effective evidence integration. By limiting repeated support from the same direction and using competing evidence from other directions to reassess candidates, MCV helps correct persistent misidentifications.

\subsection{Qualitative Results}
\label{sec:exp_qualitative}
Figure~\ref{fig:qualitative-gallery} illustrates recovery
from misleading candidates during navigation.
In the first couch example, MOCNav revises an initial
armchair misclassification after observations from other
viewing directions and continues to the actual couch.
The toilet and bed cases show similar corrections of
chair and dining-table confusions.
In the table and cabinet searches, MOCNav moves beyond
a countertop and a fireplace to reach the correct targets.
The stopping views and trajectories together illustrate
how reassessing candidate judgments allows the agent
to continue searching after encountering distractors
and make a correct stopping decision.

% \subsection{Qualitative Results}
% \label{sec:exp_qualitative}
% Figure~\ref{fig:qualitative-gallery} shows ten paired cases from HM3Dv2 (eight) and MP3D (two), covering couch, bed, toilet, table, and cabinet goals. Each pair shares the scene, goal, and starting pose. ApexNav appears above MOCNav, with an intermediate observation and the actual stopping view for each: ApexNav stops at a distractor, whereas MOCNav continues to a true target.

% \textbf{Reassessing candidates while navigating.}
% In (a), ApexNav stops at a patterned blue armchair. MOCNav also assigns a couch label to this object, but subsequent chair observations from other viewing sectors lead to a veto at step $157$. The agent continues to the actual couch and stops successfully at step $179$. Cases (b)--(d) show chairs mistaken for a bed or toilet and a dining table mistaken for a bed; MOCNav filters these candidates and continues navigating. In (e), accumulated couch evidence survives a late \emph{bed} prediction, and the agent successfully stops at the couch.

% \textbf{From false commitment to successful arrival.}
% The bed-goal episodes in (f, g) contrast false stops at a rug and a sofa with successful approaches to a bed. In (h), MOCNav proceeds beyond foreground seating clutter to the couch, while ApexNav terminates early. The MP3D examples extend this comparison to other categories: in (i), both runs misrecognize a countertop as a table, but MOCNav continues to a real table; in (j), ApexNav stops at a fireplace during a cabinet search, whereas MOCNav reaches the cabinet.

\subsection{Ablation Studies}
\label{sec:exp_ablation}

\noindent\textbf{Perception Front-ends.}
To isolate the effect of perception, we compare the
front-ends with MCV disabled while keeping the remaining
navigation settings fixed.
As shown in Table~\ref{tab:perception-frontends},
Exp.~5 achieves the highest SR of $80.1\%$ and SPL of
$40.6\%$, compared with $74.8\%$ and $36.4\%$ in Exp.~1.
Exp.~4 performs comparably to Exp.~1, whereas Exps.~2
and~3 achieve lower SR and SPL.
These results motivate selecting SAM~3.1 in Exp.~5
as the default front-end.

\noindent\textbf{Effect of MCV.}
Enabling MCV improves SR across all configurations,
with gains ranging from $1.0$ to $3.4$ percentage points.
Exp.~5 exhibits the largest gains, with SR and SPL
increasing by $3.4$ and $1.6$ percentage points,
respectively, reaching $83.5\%$ and $42.2\%$.
MCV therefore provides additional gains even with the
strongest perception front-end.
SPL improves in Exps.~2--5 and remains unchanged in
Exp.~1, showing that its effect on success-weighted
path performance varies across configurations.

\noindent\textbf{Perception Latency.}
The comparison also reveals a trade-off between navigation
performance and perception latency.
Exp.~1 is the fastest configuration at
$132\,\mathrm{ms}$ per step, while Exp.~5 has the
highest latency at $384\,\mathrm{ms}$.
We select Exp.~5 for its strongest SR and SPL,
prioritizing navigation performance at a higher
perception cost.

\noindent\textbf{MCV across Navigation Frameworks.}
Table~\ref{tab:cross-framework} evaluates MCV with ApexNav
and MSGNav on HM3Dv2.
For ApexNav, enabling MCV increases SR from $74.8\%$
to $76.2\%$, while SPL remains at $36.4\%$.
For MSGNav, both metrics improve, with SR increasing
from $73.5\%$ to $76.4\%$ and SPL from $32.8\%$
to $34.0\%$.
The consistent SR gains across the two frameworks indicate
that MCV can benefit different navigation pipelines.
SPL is also preserved or improved, supporting the
applicability of MCV as a candidate verification component
across the tested frameworks.

% \subsection{Experimental Summary}
% \label{sec:exp_summary}
% MOCNav improves SR and SPL across all three benchmarks, partly by converting FP stops into successful navigation. Front-end ablations establish the effect of perception choice; MCV adds gains with all five front-ends, supporting their complementary roles. Qualitative cases show that evidence from other directions can overturn incorrect judgments, while accumulated support can protect a true target against a single misclassification. These results support limiting repeated support within directions and integrating competing evidence across directions in 3D object memory, enabling continued observations to help correct errors.

\section{Conclusion}
\label{sec:discussion}
\label{sec:conclusion}

We presented \textbf{MOCNav}, which combines comparative perception with Multi-view Consensus Verification (MCV) for object-goal navigation. A unified front-end supplies competing category evidence, while directional memory limits repeated geometric support and revises candidate eligibility as observations accumulate. Results across three benchmarks, component ablations, and recorded evidence updates support this approach to target verification.

MOCNav relies on views acquired during navigation. Narrow corridors or unvisited lateral views can leave ambiguous candidates unresolved, and a mistakenly vetoed true target may require additional exploration before recovering eligibility. Active viewpoint selection~\cite{zhu2025strive} offers a way to obtain missing evidence. Sharing a perception model also does not make category scores calibrated probabilities. Finally, fixed angular and voxel resolutions may suit objects of different sizes unequally, suggesting object-scale adaptation as another direction for improving confirmation.
\FloatBarrier
% The LLM Usage Statement starts on page nine, after the eight-page body.

{\small
\bibliographystyle{ieeenat_fullname}
\bibliography{main}
}
\end{document}